\documentclass[runningheads]{llncs}

\usepackage{eccv}

\usepackage{eccvabbrv}
\usepackage{xcolor}
\usepackage{graphicx}
\usepackage{amsmath}
\usepackage{booktabs}
\usepackage{caption}
\usepackage{amssymb}
\usepackage{multirow}

\DeclareMathOperator*{\argmin}{arg\,min}
\DeclareMathOperator*{\argmax}{arg\,max}

\usepackage{hyperref}

\begin{document}

\title{HADDS-Net: Hybrid Attention-based Dual-Branch Dynamically Self-distilled Network for Knee-OsteoArthritis Grading}

\titlerunning{HADDS-Net for Knee Osteoarthritis Grading}

\author{Azka Rehman\inst{1} \and
Muhammad Umar Farooq\inst{2} \and
Abd Ur Rehman\inst{3} \and
Muhammad Usman\inst{4,5} \and
Junaid Qadir\inst{6} \and
Dong-Kyu Chae\inst{2}}

\authorrunning{A.~Rehman et al.}

\institute{Department of Biomedical Sciences, Seoul National University, Seoul, South Korea \and
Department of Computer Science, Hanyang University, Seoul, South Korea \and
Division of Hematology and Oncology, Mayo Clinic, USA \and
Department of Anesthesiology, Perioperative and Pain Medicine, Stanford University School of Medicine, Stanford, CA, USA \and
Department of Pathology, Stanford University School of Medicine, Stanford, CA, USA \and
Qatar University, Doha, Qatar}

\maketitle

\begin{abstract}
Knee osteoarthritis (KOA) is a common form of arthritis and a leading cause of mobility impairment in the elderly. Despite advancements, the visual assessment of KOA remains subjective, leading to diagnostic variability. Deep learning-based methods have shown promise in improving diagnostic precision; however, they fail to integrate critical \textit{radiological workflow information}, limiting their clinical applicability. To address this limitation, we propose the Hybrid Attention-Based Dual-Branch Dynamically Self-Distilled Network (HADDS-Net) for automated KOA grading. HADDS-Net extracts knee edge maps from the knee joint region and processes them through a dual-branch encoder that captures both coarse and refined features. These extracted features are then fused and processed by a bottleneck network composed of multiple hierarchical branches, including both deep and shallow layers. To optimize the Kellgren and Lawrence (KL)-grade classification, the Dynamic Self-Distillation (DSD) framework is employed, enabling knowledge transfer from the most effective branch, regardless of its depth. During inference, a self-ensemble scheme aggregates outputs from multiple branches, further enhancing classification robustness. Extensive experiments on the Osteoarthritis Initiative (OAI) dataset demonstrate that HADDS-Net significantly outperforms state-of-the-art methods, achieving superior accuracy and robustness. 
\end{abstract}

\section{Introduction}
\label{sec:intro}

Osteoarthritis (OA) is the most prevalent form of arthritis, characterized by progressive cartilage degeneration, leading to joint pain, stiffness, and reduced mobility \cite{Barnett2018Osteoarthritis,palazzo2016risk}. Among its various forms, knee osteoarthritis (KOA) is a major cause of disability, particularly in aging populations, with risk factors including genetic predisposition, obesity, joint injury, and mechanical stress \cite{Silverwood2015Current}. KOA is a progressive disease with limited non-surgical treatment options, often leaving total knee replacement as the last resort \cite{Lim2022Conservative}. The long-term management of such chronic conditions increasingly relies on mobile and digital health technologies, particularly in resource-limited settings~\cite{latif2018mobile}.

Given the importance of early diagnosis and prognosis in slowing disease progression and managing symptoms \cite{Mahmoudian2021Early-stage}, X-ray imaging remains the primary diagnostic tool for assessing structural changes in the knee joint \cite{piccolo2023imaging}. The widely adopted Kellgren and Lawrence (KL) grading system classifies OA severity from grade 0 (healthy) to grade 4 (severe OA)~\cite{jh1963radiological}. However, its reliance on subjective interpretation introduces intra- and inter-rater variability, affecting diagnostic consistency and timely intervention \cite{kohn2016classifications}. Addressing these limitations, robust computational approaches for automated and standardized assessment are needed for enhanced diagnostic reliability to facilitate early intervention. Computer-aided analysis of radiographs has already shown such benefits in related tasks, including explainable cardiomegaly detection~\cite{lee2021evaluation}, COVID-19 screening from chest X-rays~\cite{latif2020leveraging,ullah2023densely,ullah2023mtss}, and opportunistic cardiovascular risk assessment from routine chest radiographs and abdominal CT scans~\cite{rehman2026chest,rehman2025opportunistic}.

Deep learning (DL) now underpins automated analysis across diverse clinical data, from heart sounds~\cite{latif2018phonocardiographic}, facial expressions~\cite{usman2017facial}, and speech~\cite{latif2018cross} to brain MRI~\cite{ullah2020hybrid,ullah2022cascade}, lung CT~\cite{usman2020volumetric,usman2023deha}, retinal images~\cite{ullah2023ssmd,lee2025optimizing}, and computational pathology~\cite{usman2025her2}, while large language models are increasingly evaluated for clinical decision support~\cite{phongpreecha2026large}. Advances in modelling and control have similarly driven progress in other engineering systems, such as power electronics for fuel cell electric vehicles~\cite{rehman2024critical} and reliable control of AC/DC and resonant DC/DC converters~\cite{rehman2024improved,rehman2023state}. In KOA, recent DL advances have significantly improved automated grading \cite{zhao2025value}, yet existing models largely focus solely on KL grade classification without incorporating key radiological features. Approaches such as VGG19-based models \cite{chen2019fully}, Deep Siamese Networks \cite{tiulpin2018automatic}, Customized ResNet-50 \cite{wang2021automatic}, ResNet-34 with CBAM \cite{zhang2020attention}, and DC-AAE \cite{farooq2023dc} prioritize classification accuracy but overlook the core diagnostic criteria used by radiologists. Studies indicate that radiologists primarily assess knee joint edges and joint space narrowing as critical markers of KOA severity \cite{ratzlaff2018quantitative,tamez2016detecting}, yet few models explicitly incorporate these factors. To improve clinical applicability and diagnostic reliability, DL models must integrate joint boundary delineation, ensuring alignment with radiologists’ workflow and enhancing reliability for real-world use.

To bridge this gap, we propose HADDS-Net (Hybrid Attention-based Dual-Branch Dynamically Self-Distilled Network), a DL framework that explicitly integrates joint boundary delineation into the classification pipeline, aligning the model's feature extraction with the radiological workflow. Unlike prior approaches that treat knee radiographs as generic natural images, HADDS-Net first extracts clinically motivated edge maps that encode joint space and osteophyte morphology, then processes them through a dual-branch encoder equipped with hybrid hard--soft attention to focus on diagnostically relevant structures. A dynamic self-distillation strategy further improves multi-branch learning, and a self-ensemble scheme aggregates branch-level predictions at inference.

Trained and evaluated on the OAI dataset under five-fold cross-validation, HADDS-Net achieves state-of-the-art performance compared to existing methods. Our key contributions are as follows:
\begin{itemize}
\item We introduce the \textbf{Prior Joint Edge Detection (PJED)} module, an enhanced multi-directional Sobel operator that generates edge maps capturing joint space boundaries and osteophyte contours---the same structural cues that radiologists use to determine KL severity.
\item We propose a \textbf{Hybrid Attention-Based Dual Encoder (HADE)} with two complementary paths: a Coarse Feature Coding (CFC) path operating on the knee ROI and a Refined Feature Coding (RFC) path that leverages PJED edge maps as hard attention priors, further refined through learned gated attention modules.
\item We design a \textbf{Dynamic Self-Distillation (DSD)} framework that, unlike conventional self-distillation, selects the teacher branch dynamically at each training iteration based on the lowest classification loss, eliminating the assumption that the deepest branch is always the best teacher.
\item At inference, a \textbf{self-ensemble} mechanism aggregates predictions from all four hierarchical branches, exploiting complementary representations across network depths.
\end{itemize}

\section{Related Work}
\label{sec:related_work}

\subsection{Deep Learning for KL Grade Classification}
\label{subsec:dl_kl_grading}

Early efforts to automate KL grade classification from knee radiographs adopted convolutional neural networks (CNNs) in a two-stage pipeline. Antony \etal~\cite{antony2016quantifying,antony2017automatic} proposed a joint localization followed by classification approach, demonstrating that CNNs could match non-expert human performance on KL grading. Tiulpin \etal~\cite{tiulpin2018automatic} introduced a Deep Siamese Network that exploits the bilateral symmetry of knee radiographs, processing left and right knee patches jointly to improve grading consistency.

Subsequent work explored loss function design to better capture the ordinal nature of KL grades. Chen \etal~\cite{chen2019fully} trained a VGG-19 network with a novel ordinal loss that penalizes predictions proportionally to their distance from the ground-truth grade, yielding improvements over standard cross-entropy. Attention-based architectures have also been investigated: Zhang \etal~\cite{zhang2020attention} combined ResNet-34 with Convolutional Block Attention Modules (CBAM) to focus on diagnostically relevant regions, while G\'{o}rriz \etal~\cite{gorriz2019assessing} proposed an attention-based end-to-end architecture that learns to localize discriminative knee joint areas without explicit ROI extraction.

More recent approaches have further diversified the methodological landscape. Wang \etal~\cite{wang2021automatic} designed a customized ResNet-50 with task-specific modifications for KL grading. Farooq \etal~\cite{farooq2023dc} introduced a Dual-Channel Adversarial Autoencoder (DC-AAE) that leverages generative modelling to learn robust latent representations; adversarial and variational autoencoders have likewise been used for COVID-19 detection~\cite{ullah2023mtss} and brain age estimation~\cite{usman2026,rehman2026,kanwal2026deeply}. Mohammed \etal~\cite{mohammed2023knee} combined knee segmentation with ResNet-101 classification, while Wu \etal~\cite{wu2024identity} proposed IC-RDN, an identity-consistent diffusion network for data augmentation to address class imbalance. Semi-supervised methods such as the Semixup framework of Nguyen \etal~\cite{nguyen2020semixup} and the radiologist-level system of Swiecicki \etal~\cite{swiecicki2021deep} have further advanced the field by reducing reliance on large labelled datasets. Other researchers have pursued similar label-efficient strategies in different modalities, including uncertainty-guided mean teachers for breast ultrasound~\cite{farooq2023residual}, semi-supervised multi-task decoders for diabetic retinopathy~\cite{ullah2023ssmd}, semi-supervised multitask Transformers for thyroid nodules~\cite{farooq2026ssmt}, and deblurring masked image modeling for robust ultrasound segmentation~\cite{farooq2025mim}.

Despite their progress, these methods treat KL grading as a standard image classification task, operating solely on the cropped knee ROI without explicitly incorporating the structural cues---such as joint edge boundaries and joint space narrowing---that radiologists rely on during assessment.

\subsection{Edge-Aware and Anatomy-Guided Methods in Medical Imaging}
\label{subsec:edge_anatomy}

Edge detection and anatomical priors have a long history in medical image analysis. Classical operators such as the Sobel filter~\cite{kittler1983accuracy} are routinely used for ROI delineation and feature enhancement, while learned edge detectors have been integrated into segmentation pipelines to sharpen boundary predictions. Image enhancement and handcrafted gradient descriptors also remain useful within learning pipelines, as in hybrid enhancement for brain MRI classification~\cite{ullah2020hybrid} and gradient-histogram integration in PHOG-Net~\cite{alwajih2026phog}, and deep generative and Transformer models have been used to improve image quality itself through MRI motion correction~\cite{usman2020retrospective,latif2018automating} and accelerated reconstruction~\cite{usman2025complex}. In the context of attention mechanisms, Oktay \etal~\cite{oktay2018attention} proposed Attention U-Net, which introduces attention gates that learn to suppress irrelevant regions and highlight salient features for the target task. Such gating mechanisms have been widely adopted for organ segmentation and lesion detection~\cite{yan2020attention}, including brain tumor~\cite{ullah2022cascade,rehman2023selective}, mandibular canal~\cite{usman2022dual}, and teeth segmentation~\cite{kanwal2023mask}. Closely related to our hybrid attention design, hard attention driven by explicit region priors, such as adaptive ROI mechanisms for lung nodules~\cite{usman2023deha,usman2025multi}, and anatomy-guided representation learning~\cite{farooq2025anatomy} constrain feature learning to clinically meaningful structures.

Dual-branch and multi-branch architectures that process complementary information streams have proven effective in medical imaging. These designs typically pair a global context branch with a detail-oriented branch---\eg, one processing the original image and another processing edge maps, segmentation masks, or atlas-aligned features---and fuse the resulting representations to improve downstream performance~\cite{usman2024meds,usman2025multi,usman2025stroke}. Related efforts have made such architectures lightweight enough for IoT and edge deployment~\cite{iqbal2024ldmres} and have fused self-supervised foundation-model features with local image evidence for reliable dense prediction~\cite{khan2026legdino}.

However, no prior work on KL grading has combined explicit joint edge extraction with a hybrid hard--soft attention mechanism to guide feature learning toward clinically relevant anatomical structures. Our PJED module and HADE encoder fill this gap by generating multi-directional edge maps as hard attention priors and refining them through learned gating signals.

\subsection{Knowledge Distillation and Self-Distillation}
\label{subsec:kd_sd}

Knowledge distillation, introduced by Hinton \etal~\cite{hinton2015distilling}, transfers dark knowledge from a large teacher network to a compact student by matching soft probability distributions. While effective, this paradigm requires training a separate teacher model, increasing the overall computational cost.

Self-distillation eliminates the need for an external teacher by distilling knowledge within a single network. Zhang \etal~\cite{zhang2019your} proposed ``Be Your Own Teacher,'' where the deepest classifier branch of a multi-exit network serves as the teacher for shallower branches. This idea was further formalized in~\cite{zhang2021self}, demonstrating that self-distillation can improve both accuracy and compactness without additional models. Self-distillation and deep supervision have since been adopted in medical imaging, for example in lung nodule detection~\cite{usman2024meds}, IoMT-integrated sonography with dynamic self-distillation~\cite{usman2024intelligent}, brain tumor and mandibular canal segmentation~\cite{rehman2023selective,usman2022dual}, and brain age estimation~\cite{kanwal2026deeply}. Complementary to distillation, self-ensemble methods such as the random self-ensemble of Liu \etal~\cite{liu2018towards} aggregate predictions from multiple stochastic sub-networks at inference to boost robustness, and gradually deeply supervised self-ensembles have been applied to thyroid nodule segmentation~\cite{farooq2025gdssa}. Selecting the most reliable signal during optimization also echoes adaptive and optimal control strategies studied in other engineering domains, such as iterative learning control for inverters~\cite{basit2021robust}, fuzzy model predictive control~\cite{nguyen2021improved}, disturbance-observer-based control~\cite{ryu2021comparative,ryu2026robust}, and optimal and deadbeat direct torque control of motor drives~\cite{rehman2021optimal,rehman2022computationally}.

Most existing self-distillation methods assume the deepest branch is always the best teacher, which may not hold when intermediate features are more discriminative for fine-grained grading tasks. Our Dynamic Self-Distillation (DSD) framework addresses this limitation by selecting the teacher branch dynamically based on the lowest loss at each training iteration, enabling more effective knowledge transfer across branches.

\section{Proposed Methodology}
\begin{figure*}[!ht]
\centering
\captionsetup{justification=centering}
\centerline{\includegraphics[width=\textwidth]{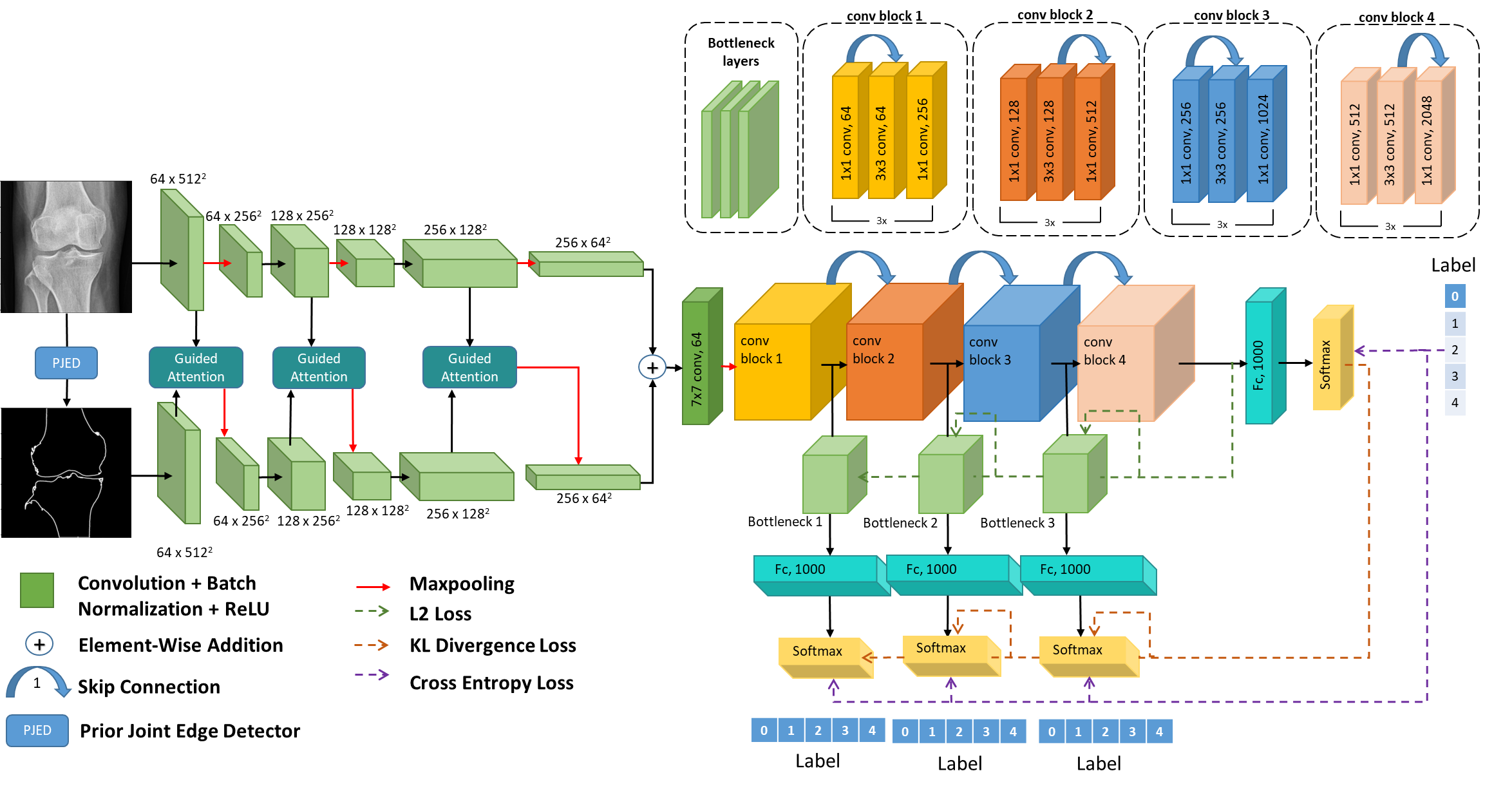}}
\caption{Illustration of our HADDS-Net.}
\label{proposed_architecture}
\end{figure*}

We propose HADDS-Net, an end-to-end framework for KL grade classification from knee radiographs. As shown in Figure \ref{proposed_architecture}, the model begins with the PJED Module, which extracts the region of interest (ROI) and generates edge maps using an enhanced Sobel operator to highlight key anatomical structures. Next, a Hybrid Attention-Based Dual Encoder processes features via (1) the \textit{Coarse Feature Coding (CFC) Path}, which captures global ROI features, and (2) the \textit{Refined Feature Coding (RFC) Path}, which integrates edge maps to refine feature representation. The outputs from both branches are fused for classification. We further introduce a DSD framework for enriching model training through multiple outputs. During inference, a Self-Ensemble Mechanism \cite{liu2018towards} aggregates predictions from different classifiers, enhancing robustness and accuracy.
\subsection{Prior Joint Edge Detection (PJED) Module}
Knee joint spacing has been shown to strongly correlate with the severity of OA, as classified by the modified KL grading system~\cite{kim2022age}. Joint Space Narrowing (JSN), a measure of the space within the knee joint, is therefore a critical metric for assessing OA severity. Leveraging this relationship, we designed the PJED Module to focus specifically on identifying the knee joint in radiographs. The PJED module generates an initial edge map of the knee joint within the predefined ROI, serving as a preprocessing step for subsequent network operations.

We enhanced the Sobel operator~\cite{kittler1983accuracy}, which traditionally computes first-order derivatives along horizontal and vertical axes but may miss key edge details in complex anatomical structures like knee bones. 
To enhance the detection of bone edges at multiple orientations and visibility of joint boundaries, we extend the Sobel operator to \textit{four orientations}---$0^\circ$, $45^\circ$, $90^\circ$, and $135^\circ$---capturing multi-directional gradient information, as follows:
\begin{equation}
    G = \sqrt{G_{0^\circ}^2 + G_{45^\circ}^2 + G_{90^\circ}^2 + G_{135^\circ}^2},
\end{equation}
where the convolution matrices for each direction ($G_{\theta^\circ}$) are defined as:
\begin{align*}
    G_{0^\circ} &= \begin{bmatrix}
        -1 & 0 & 1 \\
        -2 & 0 & 2 \\
        -1 & 0 & 1
    \end{bmatrix} * P, \quad
    G_{45^\circ} = \begin{bmatrix}
        -2 & -1 & 0 \\
        -1 &  0 & 1 \\
         0 &  1 & 2
    \end{bmatrix} * P, \\
    G_{90^\circ} &= \begin{bmatrix}
        -1 & -2 & -1 \\
         0 &  0 &  0 \\
         1 &  2 &  1
    \end{bmatrix} * P, \quad
    G_{135^\circ} = \begin{bmatrix}
         0 &  1 &  2 \\
        -1 &  0 &  1 \\
        -2 & -1 &  0
    \end{bmatrix} * P,
\end{align*}
where $P$ denotes the input image, $*$ is the convolution operation, and $G$ is the final output gradient magnitude. 

To further refine the edge map, we use a connectivity checking algorithm to identify the longest contiguous edge boundary, prioritizing primary knee bone edges while filtering out smaller, irrelevant structures. This reduces noise and enhances focus on key anatomical features essential for OA severity assessment. As a result, our PJED module generates high-quality edge maps, which allow the downstream network to analyze knee joint features accurately.

\subsection{Hybrid Attention-Based Dual Encoder (HADE) Module}

The HADE module consists of two parallel paths (Fig.~\ref{proposed_architecture}): (1) \textit{CFC}, which captures raw semantic features from the knee joint ROI, and (2) \textit{RFC}, which refines these features using knee joint edge maps generated by the PJED module . Both paths adopt a U-Net-inspired encoder \cite{ronneberger2015u}, structured into three stages, each with a convolutional layer, batch normalization, and ReLU activation; max-pooling layers connect these stages.

The key innovation lies in how the RFC path enhances features extracted by the CFC path. To achieve this, the two paths are interconnected through three Gated Attention Modules (GAMs)~\cite{oktay2018attention}. These modules take feature maps from the CFC path and refine them using gating signals derived from the RFC path. By leveraging knee joint edge maps, the GAMs suppress redundant features, enhance focus on anatomically significant regions, and progressively refine feature representations for improved knee joint analysis.

Our hybrid attention mechanism combines both hard and soft attention strategies. Initially, the PJED module provides hard attention by explicitly delineating joint boundaries, defining critical regions for analysis. As the network deepens, the GAMs dynamically generate soft attention maps, allowing the model to adaptively emphasize complex features and improve focus on relevant anatomical structures.

Formally, let $F_{\varphi}^{l}$ represent the feature maps from the CFC path's $l$-th layer, and $F_{\gamma}^{l}$ denote the refined features from the RFC path's $l$-th layer. The gating attention mechanism utilizes attention coefficients $\alpha_i \in [0, 1]$ to identify salient regions and suppress irrelevant activations. The output of the $i$-th GAM is:
\begin{equation}
F_{\gamma}^{l} = F_{\varphi}^{l} \cdot \alpha_i(F_{\gamma}^{l-1})
\end{equation}
where $F_{\gamma}^{l-1}$ represents the refined features from the previous layer, and $i \in \{1, 2, 3\}$ denotes the index of the GAM.

Finally, the outputs from the CFC and RFC paths are fused through element-wise addition, integrating coarse semantic features with refined, edge-based attention. This fused representation is subsequently processed through the network's final layers, contributing to robust and accurate KL grade classification.

\subsection{Dynamically Self-Distilled-Based Classifier}

The features extracted by the HADE module are fed into the classifier for KL grade classification, as illustrated in Fig.~\ref{proposed_architecture}. The classifier is built upon a ResNet152 backbone~\cite{he2016deep} and is structured into four hierarchical branches: one deepest branch and three progressively shallower branches. 

To enhance knowledge transfer across these branches, we propose a DSD (Dynamic Self-Distillation) framework, an extension of self-knowledge distillation methods~\cite{zhang2021self,zhang2019your}. Conventional self-distillation assumes that the deepest branch always provides the most informative supervision as a static teacher, with shallower branches acting as students. However, intermediate layers may sometimes capture critical features essential for KL grade classification. To overcome this limitation, our DSD framework dynamically selects the most proficient branch as the teacher at each training iteration, ensuring optimal knowledge transfer.

In our DSD framework, each branch independently computes its loss with respect to the ground truth labels using the cross-entropy loss:
\begin{equation}
   \mathcal{L}_{1} = \sum_{\phi=1}^{4} \textit{CrossEntropy}(\hat{y}_{\phi}, y),
\end{equation}
where $\phi$ denotes the branch index, with $\phi=1$ representing the deepest branch and $\phi=4$ the shallowest. $\hat{y}_{\phi}$ represents the prediction from the $\phi$-th branch, and $y$ is the ground truth label.

After computing $\mathcal{L}_{1}$, the teacher branch $\tau$ is dynamically selected as the branch with the lowest loss:
\begin{equation}
    \tau = \argmin_{\phi \in \{1,2,3,4\}} \textit{CrossEntropy}(\hat{y}_{\phi}, y).
\end{equation}
This dynamic teacher selection prevents reliance on a fixed teacher and allows intermediate branches to act as teachers when they demonstrate superior performance.

Once the teacher branch is selected, knowledge is distilled into student branches using two additional knowledge distillation losses:

\begin{itemize}
    \item \textit{Kullback-Leibler Divergence (KLD) Loss}: Aligns student softmax outputs with the teacher:
    \begin{equation}
        \mathcal{L}_{2} = \sum_{\phi=1}^{4} \text{KLD}(\hat{y}_{\phi}, \hat{y}_{\tau}).
    \end{equation}

    \item \textit{L2 Feature Alignment Loss}: Matches feature representations between student and teacher branches:
    \begin{equation}
        \mathcal{L}_{3} = \sum_{\phi=1}^{4} \|F_{\phi} - F_{\tau}\|_{2}^{2},
    \end{equation}
    where $F_{\phi}$ and $F_{\tau}$ denote the feature maps of the $\phi$-th student and teacher branches, respectively.
\end{itemize}

The total loss integrates cross-entropy and knowledge distillation losses:

\begin{equation}
   \mathcal{L}_{\text{total}} = (1- \eta)\mathcal{L}_{1} + \eta(\mathcal{L}_{2} + \mathcal{L}_{3}),
\end{equation}
where $\eta$ controls the impact of knowledge distillation losses.

During training, this dynamically adaptive self-distillation framework refines student branches based on the most informative teacher branch, thereby leading to improved feature learning and robust KL grade classification.

\subsection{Self-Ensemble Mechanism}
\label{self_ensemble_section}
Our architecture incorporates a quad-classifier configuration, consisting of three shallow networks and one deep network. Adopting a \textit{self-ensemble strategy} \cite{liu2018towards} is a natural choice to further boost classification accuracy, as it integrates the outputs of all classifiers during inference. This technique involves aggregating the predicted probabilities for each class from each classifier and selecting the class with the maximal cumulative probability as the definitive prediction.

Formally, let $\mathcal{N}$ denote the set of classifiers, with $\mathcal{N} = \{\theta_1, \theta_2, ..., \theta_C\}$ where $C$ is the total number of classifiers. The predicted probability vector for a given input $x$ from classifier $\theta_\phi$ is denoted as $q^\phi = \{q^\phi_1, q^\phi_2, ..., q^\phi_K\}$, where $K$ is the number of classes. The self-ensemble prediction $\hat{y}_{se}$ is computed as follows:
\begin{equation}
\hat{y}_{se} = \argmax_{k \in \{1, ..., K\}} \left( \sum_{\phi=1}^{C} q^\phi_k \right)
\end{equation}

\section{Experimental Results}

\subsection{Settings}

We used knee radiographs from the OAI dataset~\cite{nevitt2006osteoarthritis}, comprising 4,796 participants aged 45–79. Bilateral posterior-anterior (PA) fixed-flexion X-rays from the baseline cohort were selected for evaluation. The dataset comprises five KL grades (0–4), from normal (0) to severe osteoarthritis (4). For KL grade classification, we employed BoneFinder (BF)~\cite{lindner2013fully}, an automated knee localization tool based on a Random Forest Regression Voting Constrained Local Model, to extract knee joint ROIs. Manual verification confirmed BF's localization accuracy across the dataset. Extracted ROIs were resized to $512 \times 512$ pixels and intensity-normalized to $[-1,1]$. After preprocessing, 4,130 X-ray images (8,260 knee joints) were retained. The dataset was randomly split into training, validation, and testing sets (7:1:2 ratio). Five-fold cross-validation was performed to enhance model robustness. In training, the batch size was 16 and optimization was done using Stochastic Gradient Descent with a 0.9 momentum and 0.00005 weight decay. A cosine annealing learning rate schedule was applied. To ensure reproducibility, a random seed of 123 was used for both training and testing. Performance was evaluated using accuracy, precision, recall, and F1-score.

\subsection{Quantitative Analysis}
\label{sec:comparison}
To assess our framework’s effectiveness, we compare it with prior studies on automatic knee OA KL grade classification using multiple evaluation metrics (Table~\ref{res_tb_1}). HADDS-Net achieves the highest accuracy (76.45\%), precision (76.99\%), and F1 score (76.63\%) among all compared methods.

Several observations emerge from this comparison. First, methods that rely on a single standard backbone without structural priors---Deep Siamese Network~\cite{tiulpin2018automatic}, Customized ResNet-50~\cite{wang2021automatic}, VGG-19 with Ordinal Loss~\cite{chen2019fully}, and IC-RDN~\cite{wu2024identity}---cluster in the 66--70\% accuracy range, underscoring the inherent difficulty of KL grading from appearance features alone. Introducing attention (ResNet-34 + CBAM~\cite{zhang2020attention}) or generative data modelling (DC-AAE~\cite{farooq2023dc}) lifts accuracy to $\sim$75\%, indicating that guiding the network toward relevant features or augmenting the data distribution can substantially help. HADDS-Net surpasses both of these stronger baselines, which we attribute to two complementary factors: (i) the HADE module provides clinically grounded structural cues via edge maps rather than relying on the network to discover them implicitly, and (ii) DSD with self-ensemble exploits multi-depth representations that are particularly useful for the fine-grained distinctions between adjacent KL grades.

Notably, the segmentation-based pipeline of Mohammed~\etal~\cite{mohammed2023knee} achieves only 69\% despite using explicit anatomical segmentation, suggesting that segmentation alone is insufficient when the downstream classifier does not receive edge-level boundary information. By contrast, HADDS-Net feeds edge maps directly into a parallel encoding path, preserving boundary detail throughout the feature hierarchy. DC-AAE~\cite{farooq2023dc} achieves the highest recall (79.69\%), likely due to its generative augmentation strategy; however, its lower precision (74.10\%) and F1 score (75.30\%) indicate a trade-off with increased false positives, whereas HADDS-Net maintains a more balanced precision--recall profile.

\begin{table}[t]
\caption{Knee OA KL classification performance on the OAI dataset.}
\label{res_tb_1}
\begin{tabular}{|c|c|c|c|c|}
\hline
\textbf{Methods}          & \textbf{Acc. (\%)} & \textbf{Prec. (\%)} & \textbf{Recall (\%)} & \quad\textbf{F1 (\%)}\quad \\ \hline
Deep Siamese Network~\cite{tiulpin2018automatic}   & 66.87             & 68.23            & 66.83            & 67.10            \\ \hline
Customized ResNet-50~\cite{wang2021automatic}         & 69.18              & NA           & NA          & NA            \\ \hline
VGG-19 with Ordinal Loss~\cite{chen2019fully}         & 69.69             & 68.83            & 70.11            & 69.45            \\ \hline
ResNet-34 with CBAM~\cite{zhang2020attention} & 75.15             & 75.18            & 75.08            & 74.82            \\ \hline
Dual Channel-AAE ~\cite{farooq2023dc} & 75.53             & 74.10            & \textbf{79.69}            & 75.30           \\ \hline
Knee Segmentation + ResNet101~\cite{mohammed2023knee} & 69           & 67          & 67            & 65           \\ \hline
IC-RDN ~\cite{wu2024identity} & 66.8           & NA         & NA         & NA           \\ \hline
\textbf{Our HADDS-Net}       & \textbf{76.45}             & \textbf{76.99}            & 76.45           & \textbf{76.63}            \\ \hline
\end{tabular}
\end{table}

\begin{figure*}[!ht]
\centering
\captionsetup{justification=centering}
\centerline{\includegraphics[width=\textwidth]{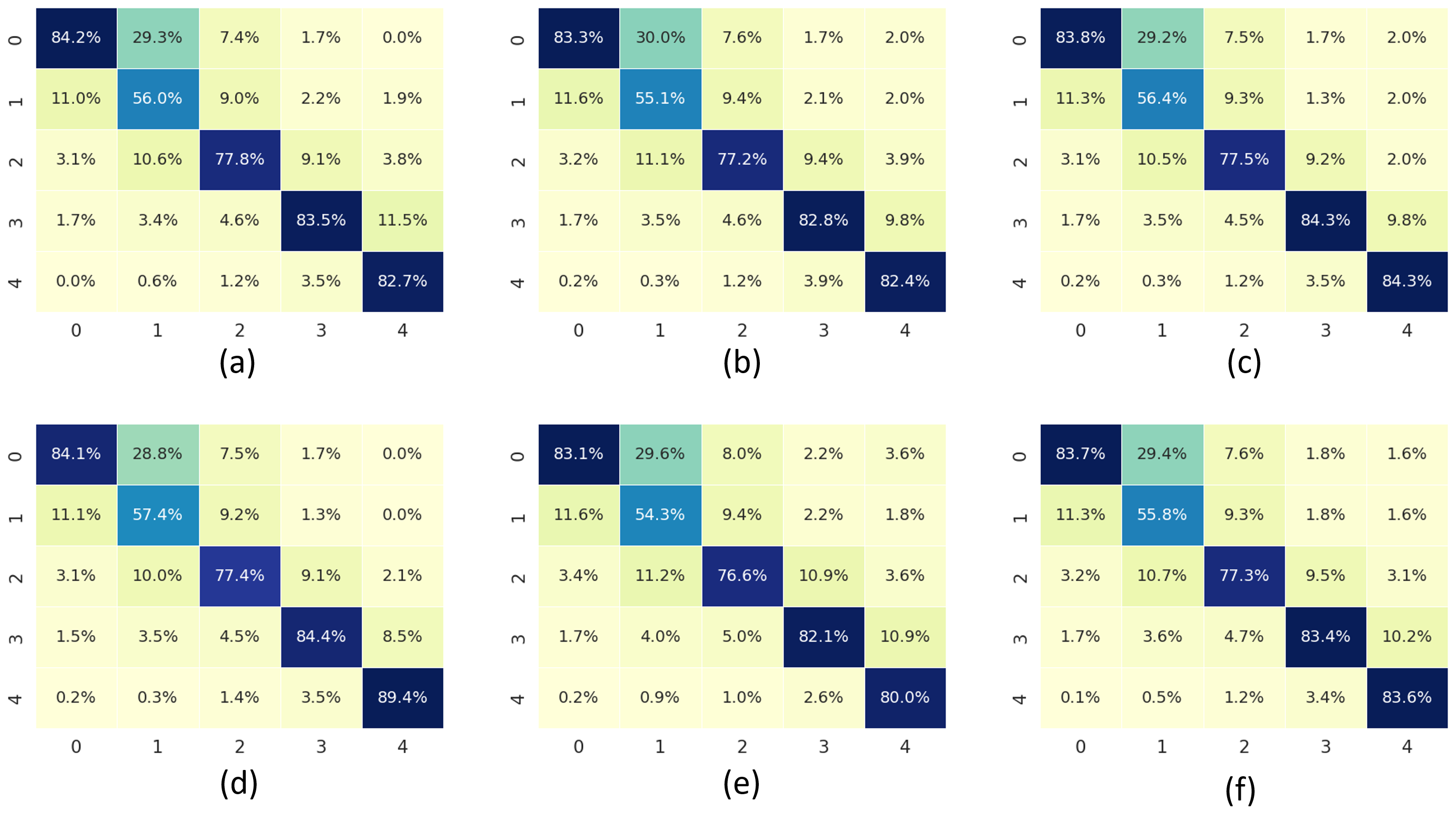}}
\caption{Confusion matrices for 5 CV folds (a–e) and the overall matrix (f).}
\label{confusion}
\end{figure*}

\subsection{Ablation Study}
Here, we assess the contribution of each component in our framework. Starting with a ResNet152~\cite{he2016deep} baseline as the bottleneck classifier, we progressively added DSD, HADE, and PJED to measure their impact. It is important to note that the model configuration excluding PJED but including HADE necessitates two inputs; hence, we provided identical ROIs to both coding paths of HADE. Table~\ref{ablation_tab} shows the results for different downgraded versions of our architecture. Under the same conditions, incorporating all three modules improved performance, with HADE providing the largest gain, boosting accuracy by 6.4\%.

\begin{table}[t]
\caption{Impact of incrementally adding components on model performance.}
\centering
\renewcommand{\arraystretch}{0.9}
\setlength{\tabcolsep}{3pt}
\begin{tabular}{c c c c c}
    \toprule
    \textbf{Bottleneck Classifier} & \textbf{DSD} & \textbf{HADE} & \textbf{PJED} & \textbf{Accuracy (\%)} \\
    \midrule
    $\checkmark$ & $\times$ & $\times$ & $\times$ & 68.3 \\
    $\checkmark$ & $\checkmark$ & $\times$ & $\times$ &  71.5 \\
    $\checkmark$ & $\checkmark$ & $\checkmark$ & $\times$ & 72.8 \\
    $\checkmark$ & $\checkmark$ & $\times$ & $\checkmark$ & 74.7 \\
    $\checkmark$ & $\checkmark$ & $\checkmark$ & $\checkmark$ & 76.4 \\
    \bottomrule
\end{tabular}
\label{ablation_tab}
\end{table}

\begin{table*}[t]
\centering
\caption{Comparison of the proposed model with baseline(HADDS-Net w/o DSD), including individual branches and self-ensemble. \textit{\textsuperscript{↓} (italicized}) indicates a decrease from baseline.}\label{table:performance}
\begin{tabular}{|c|c|c|c|c|}
\hline
\textbf{Model} & \textbf{Accuracy (\%)} & \textbf{Precision (\%)} & \textbf{Recall (\%)} & \textbf{F1 Score (\%)} \\ \hline
HADDS-Net w/o DSD & 74.70 & 74.84 & 74.63 & 74.38 \\ \hline
Classifier 1/4 & \textit{69.87 \textsuperscript{↓}} & \textit{69.70 \textsuperscript{↓}} & \textit{69.66 \textsuperscript{↓}} & \textit{69.68 \textsuperscript{↓}} \\ \hline
Classifier 2/4 & \textit{72.52 \textsuperscript{↓}} & \textit{72.43 \textsuperscript{↓}} & \textit{72.28 \textsuperscript{↓}} & \textit{72.35 \textsuperscript{↓}} \\ \hline
Classifier 3/4 & 75.13 & 75.41 & 75.05 & 75.23 \\ \hline
Classifier 4/4 (Deepest) & 75.61 & 75.86 & 75.59 & 75.72 \\ \hline
Self-Ensemble & 76.45 & 76.99 & 76.45 & 76.63 \\ \hline
\end{tabular}
\end{table*}

To further investigate the performance of DSD, we analyze each shallow model alongside the deepest one. Table~\ref{table:performance} presents the performance of individual networks and the self-ensemble mechanism. Baseline results correspond to the deepest network without DSD, while Self-Ensemble results incorporate the self-ensemble mechanism described in Section~\ref{self_ensemble_section}. The results show a clear trend: with DSD, the deepest branch (Classifier 4/4) improves from 74.70\% to 75.61\% accuracy, confirming that dynamic teacher selection benefits even the deepest branch by exposing it to knowledge from intermediate representations. Critically, both Classifiers 3/4 and 4/4 individually surpass the no-DSD baseline, demonstrating that DSD strengthens not only the final branch but also the shallower ones. The self-ensemble mechanism further lifts accuracy to 76.45\%, a 1.75\% gain over the no-DSD baseline, showing that the complementary patterns captured at different depths---from coarse structural cues in shallow branches to fine-grained textural details in deeper ones---are additive when aggregated. This validates the core design motivation: in fine-grained grading tasks such as KL classification, intermediate features can be more discriminative for certain grade distinctions, and dynamically selecting the teacher ensures that this knowledge is not discarded.

  \begin{figure}
      \centering
      \includegraphics[width=1\linewidth]{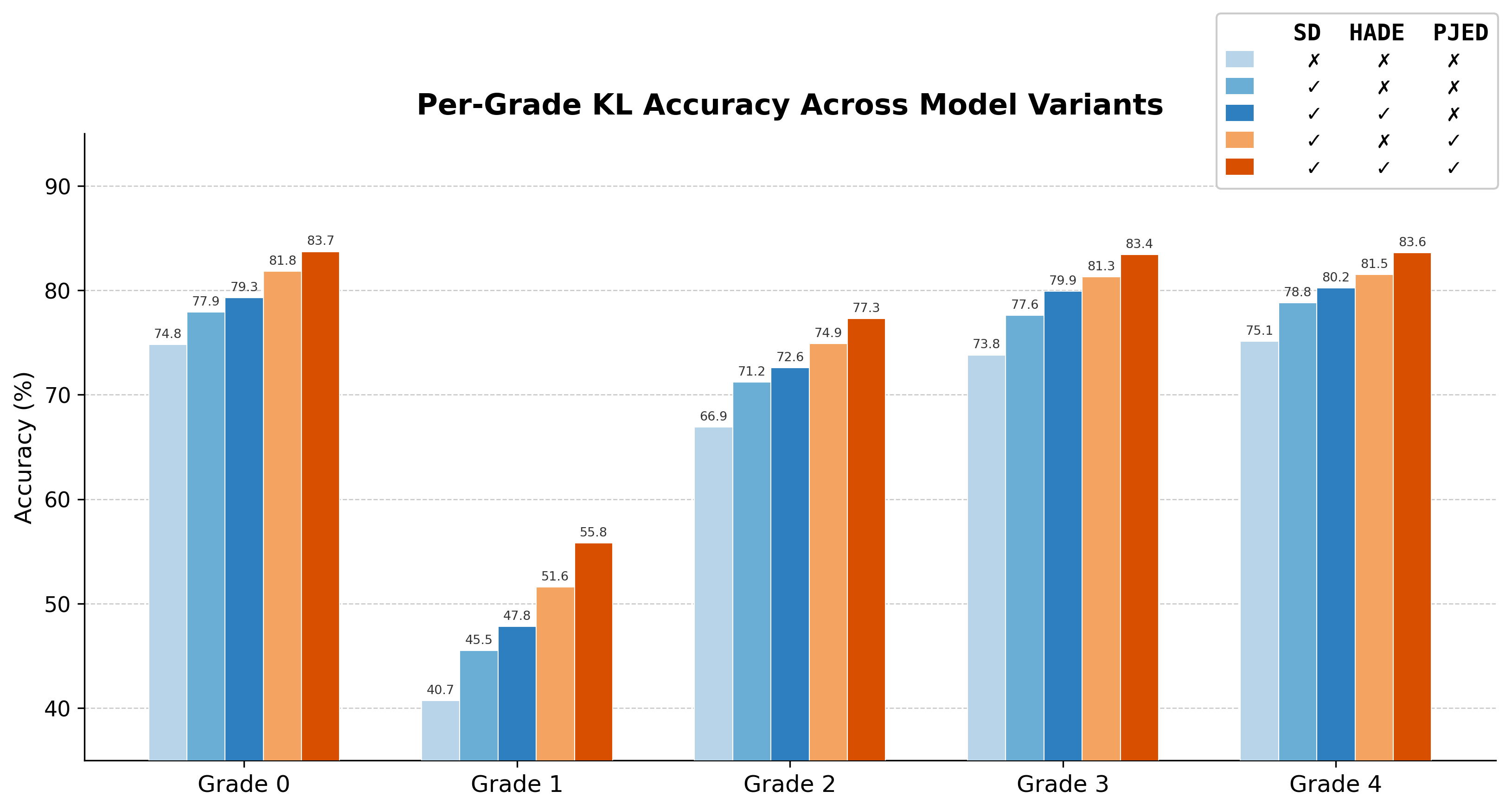}
        \caption{Per-grade accuracy across ablation configurations. Grade~1 is consistently the hardest class yet achieves the
  largest absolute gain ($+15.1\%$) when all three modules (DSD, HADE, PJED) are incorporated.} 
      \label{fig:ablation_pergrade}
  \end{figure}

 To further understand \textit{where} each component contributes,                                                                            
  Fig.~\ref{fig:ablation_pergrade} reports per-grade accuracy across
  the five model configurations.                                                                                                              
  Grade~1 (KL-doubtful) is consistently the most challenging class
  across all configurations, reflecting its inherently ambiguous
  radiographic appearance and known inter-reader disagreement in the
  literature \cite{kohn2016classifications}.
  Nevertheless, it also exhibits the largest absolute gain from
  the bottleneck to the full model ($40.7\% \rightarrow 55.8\%$,
  $+15.1\%$), indicating that the complementary cues introduced
  by DSD, HADE, and PJED are particularly beneficial for
  ambiguous cases.
  Grades~0 and~4, whose radiographic signatures are more
  pronounced, achieve the highest per-grade accuracy across all
  configurations and are least sensitive to architectural additions.

  Examining the contribution of individual components,
  DSD provides consistent gains across all grades
  (mean $+3.2\%$), with the largest improvement observed for
  Grades~1 and~4, suggesting that early-exit supervision encourages
  the network to form more discriminative representations at
  intermediate depths.
  Adding HADE further improves Grades~3 and~4 in particular,
  consistent with its dual-path design capturing structural
  asymmetries that are more pronounced in moderate-to-severe OA.
  PJED, by contrast, yields its strongest relative gain on
  Grades~1 and~2 ($+2.5\%$ and $+2.3\%$ over +DSD alone),
  where subtle joint-space narrowing and early osteophyte
  formation produce edge cues that are otherwise underweighted
  by a standard classification loss.
  The full model, combining all three modules, achieves the
  highest accuracy on every grade, confirming that DSD, HADE,
  and PJED address complementary aspects of the classification
  problem and do not exhibit redundant overlap.

  Taken together, the ablation results substantiate the design rationale behind HADDS-Net. The 8.1\% accuracy gap between the bare bottleneck (68.3\%) and the full model (76.4\%) is distributed across three orthogonal axes: DSD contributes by regularising multi-depth representations (+3.2\%), HADE by injecting structural context from the dual-branch encoder (+1.3\% over DSD alone), and PJED by supplying clinically meaningful edge priors that sharpen boundary-sensitive grades (+3.6\% over DSD+HADE). From a clinical perspective, the pronounced improvement on Grade~1---the most subjective KL category with reported inter-reader agreement as low as $\kappa \approx 0.50$~\cite{kohn2016classifications}---is particularly noteworthy, as it suggests that explicit edge-guided attention can partially compensate for the inherent ambiguity that challenges both human readers and standard classifiers.

\subsection{Robustness Analysis}
\label{sec:robustness}

  KL-grade datasets are subject to inherent class imbalance and
  inter-reader variability, making it important to verify that reported
  gains are not artefacts of a single favourable data partition.
  We therefore evaluate HADDS-Net under five-fold cross-validation on the
  full OAI dataset, with stratified splits to preserve class proportions
  across folds.

  Table~\ref{tab:robust_cv} reports per-fold and aggregate metrics.
  All four measures remain within a narrow band throughout: the maximum
  fold-to-fold swing is $1.86$\%, in accuracy (Fold~5 vs.\ Fold~4),
  and the overall standard deviation stays below $0.73$\%, across every
  metric.  The aggregate scores are consistent with the held-out split results
  reported in Section~\ref{sec:comparison}, confirming that the single
  split is representative and not optimistically biased.

  The confusion matrices in Fig.~\ref{confusion} reveal a stable
  error structure across folds: misclassifications are concentrated
  at adjacent KL grades (1$\leftrightarrow$2 and 2$\leftrightarrow$3),
  reflecting the inherently ambiguous boundary between early and
  moderate OA---a pattern consistent with radiologist inter-reader
  disagreement reported in the literature \cite{kohn2016classifications}.
  Grade-0 and Grade-4 are classified with notably higher consistency,
  as their radiographic appearance is more distinct.
  Together, these results demonstrate that HADDS-Net generalises
  reliably across different data partitions and that its performance
  is not contingent on a particular train/test assignment.
    \begin{table}[t]                                                         
  \centering                                                               
  \caption{Fold-wise performance (\%) under five-fold cross-validation.}   
  \label{tab:robust_cv}                                                    
  \setlength{\tabcolsep}{4pt}                                              
  \renewcommand{\arraystretch}{1.0}                                                 
  \begin{tabular}{ccccc}                        
  \toprule                                      
  Fold & Acc. & Prec. & Rec. & F1 \\                       
  \midrule                                      
  1 & 76.74 & 77.33 & 76.74 & 76.94 \\          
  2 & 76.07 & 76.58 & 76.07 & 76.24 \\                                                        
  3 & 76.80 & 77.32 & 76.80 & 76.96 \\                                                        
  4 & 77.25 & 77.78 & 77.25 & 77.40 \\          
  5 & 75.39 & 75.98 & 75.39 & 75.60 \\                                                        
  \midrule                                      
  Mean$\pm$Std & 76.45$\pm$0.67 & 76.99$\pm$0.73 & 76.45$\pm$0.67 & 76.63$\pm$0.68 \\                                                                
  \bottomrule                                   
  \end{tabular}                                 
  \end{table}  

\section{Conclusions}
In this work, we propose HADDS-Net, a novel framework for automatic KL grading in knee radiographs, integrating knee edge information and dynamic self-distillation to improve classification accuracy and robustness. By leveraging a self-ensemble mechanism, HADDS-Net enhances feature learning and decision-making, surpassing existing methods. Experimental results on the OAI dataset demonstrate its state-of-the-art performance, achieving superior accuracy and robustness over previous approaches. Ablation studies confirm that each module contributes significantly to performance gains. While HADDS-Net enhances KOA grading by integrating radiological workflow information, its performance may be affected by knee joint localization quality. Future work will explore adaptive localization and multi-modal integration to improve real-world applicability.

\bibliographystyle{splncs04}
\bibliography{refs.bib}

\end{document}